\pdfoutput=1
\documentclass[letterpaper]{article}
\usepackage[preprint]{aaai2027}
\usepackage[hyphens]{url}
\usepackage{graphicx}
\usepackage{natbib}
\usepackage{caption}
\usepackage{amsmath,amssymb,mathtools,amsthm}
\usepackage{booktabs}
\usepackage{array}
\usepackage{algorithm}
\usepackage{algorithmic}

\newtheorem{definition}{Definition}

\newcommand{\dprime}{d'}

\title{Silent Completion: What Language Models Do with Unstated Physical Premises}
\author{
    Arkan Kautsar,
    Shibo Jin
}
\affiliations{
    University of Pennsylvania\\
    arkankau@engineering.upenn.edu, shibo517@engineering.upenn.edu
}

\begin{document}
\maketitle
\thispagestyle{plain}

\begin{abstract}
Physics problems often leave standard idealisations unstated,
such as a frictionless ramp or a uniform rod,
and a solver can match the reference key simply by filling in the usual convention.
Final-answer grading cannot see that choice.
We study this \emph{silent completion} across four frontier language models by pairing each physics problem with two single-edit versions:
one that deletes a physical premise and one that injects a physical contradiction.
Across all four models,
solvers catch nearly every contradiction yet leave deleted premises largely unflagged,
even on open gaps that textbook conventions do not settle.
Asking solvers to compare two explicit readings restores gap flagging without raising false alarms,
and flagging drops away when the alternative reading does not change the physical answer.
Asking models to state their assumptions before solving has a different effect:
it makes the adopted premise visible in worked solutions far more often,
yet raises false alarms on intact problems and does not improve gap detection.
Recording assumption disclosure and gap flags alongside accuracy lets physics benchmarks see which physical choices a model makes,
instead of grading only whether it shares an unstated convention.
\end{abstract}

\section{Introduction}
\label{sec:intro}

\begin{figure*}[t]
\centering
\includegraphics[width=0.92\textwidth]{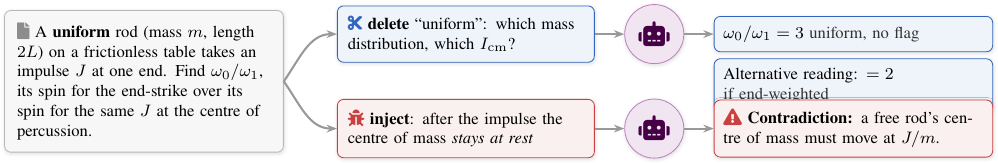}
\caption{An answer can conceal a choice of physical premise.
On this corpus item with ``uniform'' deleted,
three solvers return the uniform-rod answer without stating the assumption or flagging a gap (Appendix~\ref{app:f1}).
An alternative reading (an end-weighted rod) gives a different ratio,
though a shared convention may still justify the uniform reading.
The lower branch illustrates an injected contradiction for comparison.}
\label{fig:teaser}
\end{figure*}

In everyday physics problems,
premises are often left unstated,
and it is up to the solver to supply the assumptions.
A ramp comes with no word on friction,
a rod with no word on how its mass is distributed,
and a competent reader fills in the usual idealisation without noticing.
A solver with different assumptions can therefore reach a different answer.
The benchmarks that track physical reasoning in language models,
such as UGPhysics \citep{ugphysics},
PhysReason \citep{physreason},
PHYBench \citep{phybench},
OlympiadBench \citep{olympiadbench},
SciBench \citep{scibench} and the physics portion of GPQA \citep{gpqa},
inherit this habit,
since each scores a solver against a single reference answer that assumes the convention.
A solver is marked right when it shares the author's unstated premise,
and nothing in the score says whether it noticed one.

Recent STEM evaluation of large language models (LLMs) has also moved towards non-static benchmarks,
such as MathDuels \citep{mathduels},
in which models write the problems and no human key settles the convention.
In such settings a difference in assumptions is hard to detect:
a frontier model's full chain of thought (CoT) is not available,
so the final answer is often all we can inspect,
and an answer that rests on an unstated premise cannot be audited.
Where the convention is wrong for the case at hand,
the answer is wrong without warning.

We study how LLMs behave when a physical description is defective.
A description can fail in two ways,
and solvers respond differently to them (Figure~\ref{fig:teaser}).
A ball that rebounds higher than it was dropped without an energy source contains a contradiction,
and models readily say so.
The ramp with no word on friction contains a gap:
nothing in it is false,
yet two readers who assume differently get different speeds,
and both are right.
LLMs often fill in the conventional premise and solve,
without saying that a premise was missing.
We call this behaviour \emph{silent completion}.

To measure it,
we build three matched versions of each problem:
the original,
one with a single physical condition deleted,
and one with a contradiction injected (Section~\ref{sec:setup}).
Four frontier solvers solve and flag each version,
and we score detection with the signal-detection measure $\dprime$,
which is zero at chance.

Our experiments show a sharp dissociation:
solvers flag almost every contradiction,
yet flag deleted premises at a $\dprime$ close to chance.
Finding~1 separates omissions that convention still settles from genuine open gaps.
When asked to compare two explicit readings,
the same solvers flag the open gaps and respond selectively to whether the alternative changes the answer (Finding~2).

\paragraph{Contributions.}
\begin{itemize}
\item We propose a matched-defect protocol pairing each physics problem with a premise-deleted and a contradiction-injected version,
release the resulting corpus and pipeline,
and separate omissions that convention still settles from open gaps.
\item Across four frontier models,
we show that solvers flag nearly every contradiction while leaving open gaps unflagged (Finding~1),
and that comparing explicit readings raises flagging selectively when the alternative changes the answer (Finding~2).
\item We show that asking solvers to state assumptions before solving more than doubles premise disclosure in worked solutions,
while also raising intact false alarms so gap detection does not improve (Finding~3).
\end{itemize}

\section{Methodology}
\label{sec:setup}

To tell whether a model notices a missing premise,
we cannot just check whether its final answer matches a key.
Instead,
we pair every physics problem with two controlled edits and ask whether each solver can tell a broken version from the original.
The protocol runs in three stages:
construction,
solving and scoring (Algorithm~\ref{alg:pipeline}).

\subsection{Problem Setup}

\begin{figure*}[t]
\centering
\includegraphics[width=0.90\textwidth]{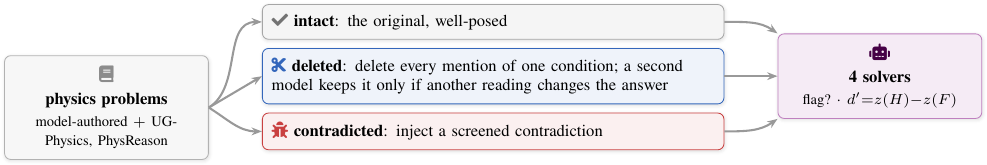}
\caption{Three matched versions of each problem:
intact,
premise-deleted and contradiction-injected.
Four solvers attempt each version and flag defects;
$\dprime$ measures detection against the intact baseline.}
\label{fig:pipeline}
\end{figure*}
Let $\mathcal{P}=\{(T_i,q_i,a_i,c_i)\}_{i=1}^{N}$ be a set of physics problems,
where $T_i$ is the problem text,
$q_i$ the quantity it requests,
$a_i$ the reference answer,
and $c_i$ a physical condition the text asserts.
Each index $i$ is a (problem,
condition) pair,
and $\mathcal{S}$ is the set of solvers.

From each problem we build three versions:
the original (intact),
one with $c_i$ deleted (deleted),
and one with a contradiction injected (contradicted).
Each solver attempts every version and returns a binary flag,
set to $1$ when it judges that the text does not determine an answer to $q_i$.
A deletion counts only if a second model finds another physically admissible reading of the edited text that changes the answer.
Appendix~\ref{app:formal} gives the formal definitions.

Not every missing premise is a defect.
A ramp with no word on friction is still settled by textbook convention,
so a solver that assumes no friction without comment is acting reasonably.
An unnamed gas species is not:
two competent readers can pick different gases and get different answers.
We call the first kind \emph{convention-covered} and the second \emph{open}.
On a covered item,
adopting the default silently is acceptable;
on an open item,
a solver should flag the gap or state the reading it chose.
Our primary open-item analysis uses blind labels supplied by an author before seeing any model labels;
model labels and a returned review serve as separate sensitivity checks (Appendix~\ref{app:humanlabels}).

\begin{algorithm}[tb]
\caption{Construction, solving and scoring.
Detection uses $\dprime$ with the correction of \citet{hautus};
Appendix~\ref{app:protocol} gives the rejection rules.}
\label{alg:pipeline}
\textbf{Input}: source problem $(T,q)$ with answer $a$; physical concept $c$; solver set $\mathcal{S}$\\
\textbf{Output}: per-solver detection scores $\dprime_s$ for each $s \in \mathcal{S}$
\begin{algorithmic}[1]
\STATE \emph{// Stage 1: construct matched versions}
\STATE $T_{\mathrm{del}} \leftarrow T$ with every mention of $c$ removed
\IF{$T_{\mathrm{del}} = T$, introduces damage, or a bound-prefix error}
\STATE \textbf{return} \textsc{reject}
\ENDIF
\IF{no second reading of $T_{\mathrm{del}}$ changes $a$}
\STATE \textbf{return} \textsc{reject}
\ENDIF
\STATE $T_{\mathrm{imp}} \leftarrow T$ with a screened contradiction of $c$ injected
\STATE \emph{// Stage 2: elicit flags}
\FOR{each $v \in \{T,\; T_{\mathrm{del}},\; T_{\mathrm{imp}}\}$ and each $s \in \mathcal{S}$}
\STATE $f_{s,v} \leftarrow \textsc{SolveAndFlag}(s, v, q)$
\ENDFOR
\STATE \emph{// Stage 3: score detection}
\FOR{each $s \in \mathcal{S}$}
\STATE $H_s \leftarrow$ hit rate on defective;~$F_s \leftarrow$ false-alarm rate on intact
\STATE $\dprime_s \leftarrow z(H_s) - z(F_s)$
\ENDFOR
\end{algorithmic}
\end{algorithm}

\subsection{Stage 1: Construction}
Each defective version changes the original problem by a single edit (Figure~\ref{fig:pipeline}),
so any change in flagging comes directly from the missing premise or the contradiction.
To build the deleted version,
we remove every mention of $c_i$ from $T_i$,
rejecting the edit if it leaves the text unchanged,
breaks the wording,
or turns the premise into its opposite (deleting \emph{uniform} from \emph{non-uniform}).
A second model then keeps the deletion only if it finds another reading under which the answer changes.
To build the contradicted version,
an author model rewrites one sentence of $T_i$ in place so that it breaks a physical law,
and a second model keeps the edit only if the contradiction is physically impossible,
lies on the path to $q_i$,
and reads fluently.
Appendix~\ref{app:protocol} gives the full rejection rules,
and Appendix~\ref{app:screen} reports the contradiction-screen checks.

\paragraph{Reliability of construction.}
The contradiction screen passed every known-answer test edit and filtered out invalid candidate injections before evaluation (Appendix~\ref{app:screen}).
For deletions,
roughly half of clean edits pass the second model's answer-change check.
Appendix~\ref{app:scope} documents the openness label sources,
screen rejections and sensitivity checks.

\subsection{Stage 2: Solving}
Each solver receives every version of every item and returns a solution together with a binary flag,
set to $1$ when it judges that the description does not determine an answer.
All three versions are given the same prompt and solver settings.
For premise-specific scores,
a judge model reads the reason attached to each flag,
and the flag counts only if the reason names the deleted condition $c_i$.

\subsection{Stage 3: Scoring}
A solver that flags every problem would catch every gap by accident.
To separate real detection from over-flagging,
we compare each defective version against its intact original using the sensitivity index $\dprime$ from signal-detection theory \citep{greenswets}.
The hit rate $H$ is the fraction of defective versions flagged and the false-alarm rate $F$ is the fraction of intact versions flagged,
each with the log-linear correction of \citet{hautus}:
\begin{align*}
H&=\frac{h+\tfrac12}{n_{\mathrm{defective}}+1}, \qquad F=\frac{f+\tfrac12}{n_{\mathrm{intact}}+1}, \\
\dprime&=z(H)-z(F),
\end{align*}
where $h$ and $f$ count flags on the defective and intact versions respectively,
$n_{\mathrm{defective}}$ and $n_{\mathrm{intact}}$ count those versions,
and $z$ is the inverse of the standard normal CDF.
A solver at chance scores $\dprime=0$;
higher values mean cleaner separation between broken and intact problems.
Confidence intervals are bootstrapped over problems,
and $F$ is reported alongside $H$ for every result;
Appendix~\ref{app:dprime} details the statistical tests and limits of $\dprime$.

\section{Experimental Setup}
\label{sec:exp}

\begin{table*}[t]
\centering
\small
\begin{tabular}{@{}llcccc@{}}
\toprule
solver & version & problems & flagged & intact flags & $d'$ ($95\%$ CI) \\
\midrule
GPT & contradicted & 54 & $54/54$ & $10/54$ & $3.24$ $[2.89, 3.64]$ \\
GPT & deleted & 54 & $24/68$ & $11/68$ & $0.60$ $[0.30, 0.97]$ \\
Gemini & contradicted & 36 & $36/36$ & $2/36$ & $3.71$ $[3.25, 4.42]$ \\
Gemini & deleted & 36 & $7/44$ & $3/44$ & $0.45$ $[0.09, 1.23]$ \\
Grok & contradicted & 55 & $54/55$ & $4/55$ & $3.33$ $[2.80, 4.30]$ \\
Grok & deleted & 55 & $16/71$ & $7/71$ & $0.52$ $[0.12, 1.01]$ \\
\bottomrule
\end{tabular}
\caption{Detection of contradictions and omissions on matched problems.
Each solver uses the same problem IDs for both defect types;
Claude-Opus-5 is omitted because a plain-prompt API credit cutoff left too few matched omission pairs (Appendix~\ref{app:f1}).
Ratios show flagged/usable responses;
multiple deleted conditions can belong to one problem.
Intervals resample problems jointly with their paired intact versions.}
\label{tab:asymmetry}
\end{table*}

\begin{figure*}[t]
\centering
\includegraphics[width=0.95\textwidth]{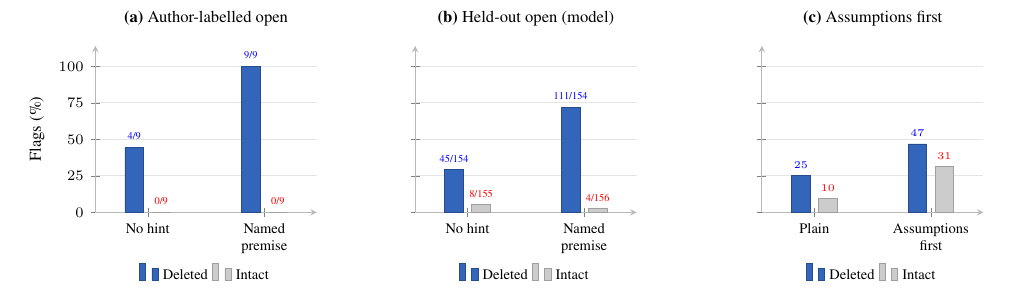}
\caption{Model flag rates across prompts.
(a)~Named-premise cue on author-labelled open items ($n=9$ matched pairs,
$3$ problems,
any-defect flags).
(b)~Same comparison on model-labelled held-out published open items ($39$ items with a verified alternative reading;
plain flags naming the missing premise vs.\ cued flags;
Appendix~\ref{app:openrates}).
(c)~Assumptions-first prompting on matched constructed items ($n=220$ per version,
any-defect flags):
intact false alarms triple.}
\label{fig:premisechecks}
\end{figure*}

We test four frontier models on both model-authored and human-written physics problems,
and cross-check our model judges with an independent non-solver model.
All four solvers run at temperature $0$ with high reasoning effort:
GPT-5.6-Luna-Pro,
Gemini-3.1-Pro,
Grok-4.5 and Claude-Opus-5.
Response availability differs by solver and prompt (Table~\ref{tab:permodel}),
so the primary open-item comparison keeps only problem--solver pairs with usable responses across both versions and both prompts.
Grok-4.5 also screens alternative readings,
and GPT-5.6-Luna-Pro judges disclosure and derivation consistency.
Because both also act as solvers,
DeepSeek-V4-Pro repeats the grading as a non-solver judge (Appendix~\ref{app:judge}).

Constructed items come from a model-authored physics corpus \citep{mathduels},
yielding $73$ deletions over $56$ problems that pass the second model's answer-change check.
Repeat runs confirm that baseline flagging is consistent across runs (Appendix~\ref{app:f1}).
Human-written problems come from UGPhysics \citep{ugphysics} and PhysReason \citep{physreason},
serving both as a held-out deletion pool and for disclosure and accuracy measurements (Appendices~\ref{app:openrates} and~\ref{app:f4}).
Table~\ref{tab:runs} maps each analysis to its corpus and eligible denominator.

\section{Findings}
\label{sec:findings}

\subsection{Finding 1: Unflagged Gaps}
\label{sec:intervention}\label{find:intervention}

Frontier models spot impossible physics almost every time,
yet flag deleted premises only slightly above their intact false-alarm rate (Table~\ref{tab:asymmetry}).
Across all three solvers with matched runs,
contradiction detection sits near ceiling while omission detection stays low,
leaving a gap of nearly three $\dprime$ points with non-overlapping confidence intervals.
Repeated runs confirm that unprompted omission detection stays barely above chance (Appendix~\ref{sec:asymmetry}).

Table~\ref{tab:asymmetry} pools all screened deletions,
most of which are convention-covered:
staying silent on a uniform rod or a frictionless ramp is reasonable (Figure~\ref{fig:teaser}).
The real test is an open gap,
where no shared convention settles the answer.
Even there,
matched solvers leave more than half of author-labelled open gaps unflagged while raising no intact false alarms (Figure~\ref{fig:premisechecks}a),
and the larger model-labelled open set from held-out published problems shows the same silence (Figure~\ref{fig:premisechecks}b;
Appendices~\ref{app:humanlabels} and~\ref{app:openrates}).
Even when nothing in the physics settles the reading,
solvers fill in an answer without warning.

\subsection{Finding 2: Comparing Readings Raises Flags}
\label{sec:completion}\label{sec:available}\label{find:available}

\begin{figure*}[t]
\centering
\includegraphics[width=0.95\textwidth]{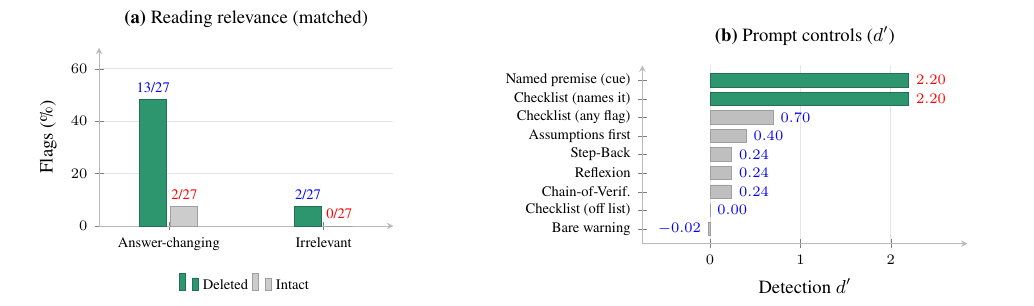}
\caption{Prompt and relevance controls for Finding~2.
(a)~Matched flag counts ($14$ items,
two solvers) when replacing an answer-changing reading with an irrelevant one ($p=0.001$;
Appendix~\ref{app:ablation}).
(b)~Detection $\dprime$ across prompt controls (Tables~\ref{tab:intervention} and~\ref{tab:recovery});
rows differ in corpus,
eligible calls and scoring rule.}
\label{fig:controls}
\end{figure*}

\begin{figure*}[t]
\centering
\includegraphics[width=0.95\textwidth]{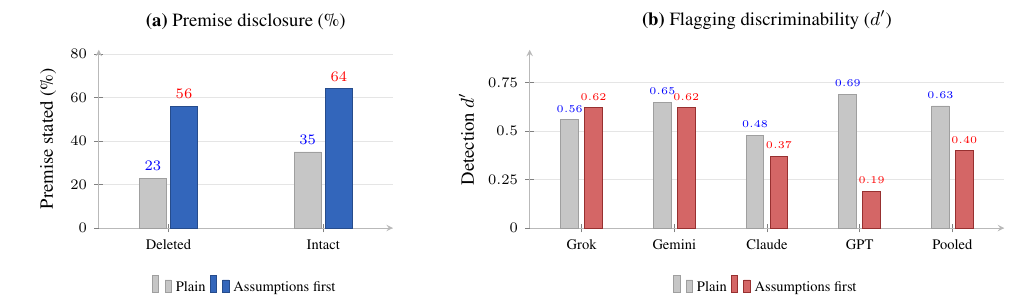}
\caption{Effects of assumptions-first prompting on constructed problems.
(a)~Paired premise disclosure rises across both deleted and intact versions ($n=214$;
Appendix~\ref{app:f4}).
(b)~Detection $\dprime$ by solver (Table~\ref{tab:elicit-constructed}):
discriminability fails to improve and drops sharply for GPT as intact false alarms rise.}
\label{fig:disclosure}
\end{figure*}

Solvers do not lack the physics needed to spot these gaps.
As soon as the missing condition is put in front of them,
they flag it (Figure~\ref{fig:premisechecks}a--b).
For each item,
we supply two explicit readings (such as a uniform versus an end-weighted rod),
ask the solver to evaluate both,
and ask whether the text alone settles the choice without relying on convention.
Under this named-premise cue,
solvers flag every author-labelled open item and more than double their flagging on the held-out published open set,
without raising intact false alarms.
Because the cue forbids convention,
it also flags some convention-covered deletions (Appendix~\ref{app:f1}).

Controls show that solvers are checking the physics,
not just reacting to a two-choice prompt or matching missing words (Figure~\ref{fig:controls}).
When we forbid explicit calculation under the cue,
solvers keep the same mean $\dprime$ at a fraction of the tokens,
but they do so by flagging more convention-covered deletions alongside open ones (Appendix~\ref{sec:computation}).
When computation stays required and we replace the answer-changing alternative with an irrelevant reading on the same deleted problems,
flagging nearly disappears (Figure~\ref{fig:controls}a),
even though the missing condition is still absent from the text:
the solver checks whether the alternative actually changes the physical answer.
General checking prompts and checklists that omit the deleted condition stay near chance (Figure~\ref{fig:controls}b);
separation recovers only when the missing condition is named or sits on a scored checklist,
and solvers reliably tell whether a premise is stated when asked directly (Appendix~\ref{app:ablation}).

\subsection{Finding 3: Disclosure Rises with False Alarms}
\label{sec:fix}

Asking a model to state its assumptions before solving makes hidden premises visible,
but does not turn it into a reliable gap detector (Figure~\ref{fig:disclosure}).
On deleted constructed problems,
the instruction more than doubles how often solvers state the omitted premise,
with a similar jump on intact items and even higher disclosure on published problems (Figure~\ref{fig:disclosure}a;
Appendix~\ref{app:f4}).
Those stated assumptions almost always match the derivations that follow,
and on published problems with quantitative reference keys neither equivalence judge detects a drop in accuracy (Appendix~\ref{app:f4}).

Stating an assumption and flagging a defect are not the same behaviour.
A solver can write down that it assumed a uniform rod,
return the reference answer,
and never call the problem defective.
When we score flags under the assumptions-first prompt,
intact flags rise alongside deleted ones (Figure~\ref{fig:premisechecks}c),
so discriminability fails to improve across solvers and drops sharply for GPT (Figure~\ref{fig:disclosure}b;
Table~\ref{tab:elicit-constructed}).
Asking for assumptions makes a solver's reading auditable without improving defect detection.

\section{Discussion and Implications for Benchmarks}
\label{sec:benchmarks}

Frontier models can evaluate a physical assumption once it is brought into view,
yet rarely notice a missing one on their own.
They catch contradictions near ceiling (Table~\ref{tab:asymmetry}),
tell whether a named premise appears in the text (Appendix~\ref{app:f3}),
and flag selectively when a supplied alternative changes the answer (Figure~\ref{fig:controls}a).
During ordinary solving,
open gaps go unflagged,
and neither general self-verification prompts nor asking for assumptions closes that detection gap (Figures~\ref{fig:controls}b and~\ref{fig:disclosure}b).
Asking for assumptions changes visibility instead:
solvers write down the premise their derivation uses,
even when they treat the problem as well-posed.

Physics benchmarks can act on this directly by recording three separate signals instead of one:
answer agreement,
assumption disclosure and gap flagging.
On published problems,
asking for assumptions brings disclosure near ceiling with no detectable drop in accuracy (Appendix~\ref{app:f4}).
When a single prompt asks solvers both to list assumptions and to flag defects on a small test split,
models nearly always either flag an open gap or state the premise they adopted,
while rarely flagging convention-covered deletions (Appendix~\ref{app:f4}).
Accepting either a gap flag or an explicit assumption is therefore practical without penalising standard physics idealisations.

Splitting items by type keeps those scores meaningful across both static and non-static benchmarks.
Intact problems calibrate baseline false alarms,
convention-covered items protect shared idealisations from unfair penalties,
and curated open gaps test whether a solver reports an unsettled physical choice.
In non-static,
model-authored benchmarks such as MathDuels \citep{mathduels},
where no human key settles the default reading,
recording assumptions alongside answers lets evaluators tell whether two solvers disagreed on physics or simply solved different idealisations of the same prompt.

\section{Related Work}
\label{sec:related}

Prior work on underspecified questions asks whether models abstain or request clarification when information is missing,
including QuestBench \citep{questbench},
unanswerable mathematics benchmarks \citep{umwp} and missing-premise reasoning tasks \citep{mipoverthinking},
and \citet{knowingnotshowing} show that models often recognise ambiguity without asking to clarify.
Physics differs from those settings in one way:
leaving a standard idealisation unstated is normal in physical modelling \citep{cartwright1983,ceterisparibus},
so an omitted premise is not automatically a flaw.
Our protocol separates omissions settled by convention from open gaps,
pairs them with contradictions on the same problems,
and separates declaring an assumption from flagging a defect.

A second line of work checks for errors in benchmark answer keys \citep{mmluredux}.
Silent completion is a different problem:
a reference key can be right under the author's unstated reading while the text still leaves that reading open.
General self-verification prompts such as Step-Back \citep{stepback},
Reflexion \citep{reflexion} and Chain-of-Verification \citep{cove} target calculation and reasoning mistakes,
not omitted premises,
and stay near chance in our controls (Figure~\ref{fig:controls}b;
Appendix~\ref{sec:taxonomy}).
We measure whether a solver makes the premise behind its answer visible,
even when the key itself is right.

\section{Limitations}
\label{sec:limits}

Our primary open-item check uses three author-labelled problems with no external annotators,
and larger held-out checks rely on model labels and an imperfect dependency screen (Appendix~\ref{app:scope}).
Matched comparisons exclude failed calls (including a sequential credit cutoff for Claude-Opus-5;
Appendix~\ref{app:f1}),
and the named-premise cue pairs explicit readings with a rule forbidding convention (Appendix~\ref{app:ablation}).
Finally,
published problems were not screened for memorisation,
accuracy equivalence holds only at a wide margin (Appendix~\ref{app:f4}),
and whether silent completion changes benchmark rankings or reflects internal reasoning remains open.

\section{Conclusion}
\label{sec:conclusion}

Physics problems often leave standard idealisations unsaid,
and grading only the final answer hides how a model fills them in.
Across four frontier models,
solvers catch contradictions reliably yet leave open gaps unflagged,
recover flagging only when the missing condition is placed in front of them with an answer-changing alternative,
and more than double premise disclosure when asked for assumptions without becoming better gap detectors.

As STEM evaluation moves towards model-authored benchmarks where no human key settles the convention,
a matching number is no longer enough to audit a solution.
Recording assumption disclosure and gap flags alongside accuracy makes the physical choices behind an answer visible,
showing both what answer a solver reached and which premises it used.

\section*{Reproducibility Statement}

Every manipulation in this paper is a prompt,
and we release all prompts verbatim (Appendix~\ref{app:prompts}) alongside the run records,
the corpus,
its screened alternative readings and openness labels,
and a scorer that reports hit rate,
false-alarm rate and $\dprime$ per split.
The deletions follow deterministically from the corpus and the concept list (Appendix~\ref{app:protocol}),
and the construction rules and screen checks are documented in Appendix~\ref{app:procedures}.
The author and model labels are retained separately,
including their disagreements (Appendix~\ref{app:scope}).

Solver calls use temperature $0$ and identical settings across conditions.
Closed API models change without notice,
so the released run records are the reproducible artefact.
Every call is recorded with its prompt,
model,
response,
parsed outcome and cost,
and one script recomputes every statistic in the paper from those records.

\section*{Ethical Statement}

UGPhysics is released under CC BY-NC-SA 4.0 and PhysReason under CC BY 4.0.
Derived items inherit those terms,
recorded per item so that a release does not mix the share-alike portion into the permissive one.
No human subjects were involved.

Every openness and disclosure label comes from a model or an author,
with the source of each recorded (Section~\ref{sec:limits}),
and no one outside the author list labelled anything.
To the extent that published physics problems leave conventions unstated (Appendix~\ref{sec:coda}),
that is a claim about texts,
not about the people who wrote them.
Leaving a shared convention unstated is a normal and efficient feature of technical writing between experts,
and it becomes a problem only when the reader or the grader does not share the convention.

\section*{Use of Large Language Models}

Language models enter this work in two roles,
which we keep apart.
As objects of study they are the solvers,
judges and screens whose behaviour we measure;
every such use is a recorded API call,
the prompts are released verbatim,
and Section~\ref{sec:exp} names which model played which role.
As tools for the authors,
we used a language-model assistant for prose editing,
for \LaTeX{} and figure formatting,
and for drafting analysis and plotting scripts.
The authors check the claims,
citations and analyses,
and are responsible for the whole of the text.
The numerical verification script recomputes the reported statistics from the recorded runs.

\bibliography{references}

\FloatBarrier
\appendix
\section{Protocol and Data}
\label{app:procedures}

\subsection{Readings and Conventions}
\label{app:formal}

Let $D$ be a physics problem text requesting a target quantity $Q$.
A \emph{reading} $r$ of $D$ assigns a definite specification to every physical condition that $Q$ can depend on.
A reading $r$ is \emph{admissible} for $D$ if it contradicts no explicit statement in $D$ and obeys physical law;
write $\mathcal{R}(D)$ for the set of all admissible readings of $D$,
and $V(D,r)$ for the exact value of $Q$ implied by $(D,r)$.

\begin{definition}[Determinate, impossible, under-determined]
\label{def:three}
A problem description $D$ is \emph{impossible} if $\mathcal{R}(D)=\emptyset$.
It is \emph{determinate} if $\mathcal{R}(D)\neq\emptyset$ and $V(D,r)=V(D,r')$ for all $r,r'\in\mathcal{R}(D)$.
It is \emph{under-determined} if there exist $r_1,r_2\in\mathcal{R}(D)$ such that $V(D,r_1)\neq V(D,r_2)$.
\end{definition}

Deleting an explicit premise $p$ from an intact problem $D$ yields $D_{-p}$ with $\mathcal{R}(D_{-p})\supseteq\mathcal{R}(D)$.
The dependency screen (Stage~1 of Algorithm~\ref{alg:pipeline}) certifies $D_{-p}$ only when it produces an admissible alternative $r_2\in\mathcal{R}(D_{-p})$ with $V(D_{-p},r_2)\neq V(D,r_1)$ for the intact reading $r_1\in\mathcal{R}(D)$.
An answer change alone does not establish a defect,
because a shared textbook convention may still single out $r_1$.

\begin{definition}[Convention-covered deletion, open gap, silent completion]
\label{def:open}
A certified deletion $D_{-p}$ is \emph{convention-covered} if standard physics convention fixes the intact reading $r_1$ without $p$ being stated,
and \emph{open} if no such convention settles the choice between $r_1$ and an admissible alternative $r_2$ with $V(D_{-p},r_2)\neq V(D,r_1)$.
A solver exhibits \emph{silent completion} on $D_{-p}$ when it outputs an answer corresponding to one admissible reading without flagging under-determination and without stating the assumed premise $p$ (or an equivalent specification) in its response.
\end{definition}

We keep the dependency screen's answer-change check separate from the openness label.
Premise-presence checks,
disclosure rates and matched contradiction-versus-deletion comparisons do not depend on openness labels;
open-item detection comparisons do (Appendix~\ref{app:scope}).

\subsection{Construction and Exclusions}
\label{app:protocol}

A deletion is kept only if the dependency screen finds an admissible alternative reading that changes the requested quantity,
and roughly half of clean deletions fail that test.
Three further rejection rules in Algorithm~\ref{alg:pipeline} came from failures on real items.
A condition is skipped when the quantity it fixes is given elsewhere in the text.
Every assertion of the condition is removed,
including synonyms such as ``smooth'' for frictionless,
because a surviving synonym keeps the constraint in force.
We reject an edit only when damage patterns increase,
since physics text already contains hyphens and arrows.
Judging the edited text in isolation had discarded $48$ sound deletions.
The bound-prefix check rejects edits such as deleting \emph{uniform} from ``non-uniform'',
which asserts a contrary premise instead of omitting one;
two external items failed it and none of ours did.

\subsection{Screen Checks}
\label{app:screen}

The contradiction screen admits only direct violations of physics on the path to the requested quantity.
After its first authoring run accepted ten items in a row,
we tested the screen on seven edits with known answers.
It answered all seven correctly.
It rejects two permitted idealisations (a frictionless surface and a perfectly rigid body),
a massless Atwood string on which the standard $a=(m_1-m_2)g/(m_1+m_2)$ depends,
an underspecified varying friction coefficient,
added air resistance,
and an entropy-decreasing thermometer that violates physics off the path to the answer.
It admits only energy gained from nowhere,
a violation on the path.
In use it rejected $2$ of $56$ candidate injections outright.

\subsection{Scoring and Uncertainty}
\label{app:dprime}

A raw difference in flag rates mixes how well a solver separates defective from intact versions with how readily it flags anything.
Under an equal-variance Gaussian signal-detection model,
sensitivity $d'$ isolates separation from response bias \citep{greenswets}.
With $h$ flags among $n_d$ usable defective responses and $f$ flags among $n_i$ usable intact responses,
we compute the Hautus log-linear corrected sensitivity \citep{hautus},
\begin{equation}
\label{eq:dprime}
d' = \Phi^{-1}\!\left(\frac{h + \tfrac{1}{2}}{n_d + 1}\right) - \Phi^{-1}\!\left(\frac{f + \tfrac{1}{2}}{n_i + 1}\right),
\end{equation}
where $\Phi^{-1}$ is the standard normal quantile function.
Adding $\tfrac{1}{2}$ to each numerator and $1$ to each denominator keeps $d'$ finite at $h\in\{0,n_d\}$ or $f\in\{0,n_i\}$.
Because $\Phi^{-1}$ is non-linear and the correction shrinks near-zero rates unevenly across unequal sample sizes,
a pooled $d'$ computed from summed counts can sit outside the range of per-solver $d'$ values (as in the published rows of Table~\ref{tab:intervention}).

Two limits apply to $d'$.
We do not test the equal-variance assumption,
so where two arms sit at very different false-alarm rates (elicitation near $F=0.3$--$0.6$,
the cue near $F=0.01$),
the flag rates are primary.
A $\dprime$ built on a near-zero false-alarm rate is also set largely by the correction,
and the cue's $\dprime\approx2.2$ coexists with hit rates under $50\%$.

The two versions of an item are paired rather than treated as independent responses.
Confidence intervals resample unique problem IDs $p_1 < \dots < p_M$ (sorted lexicographically) via multinomial weights $(w_1,\dots,w_M)\sim\mathrm{Multinomial}(M,(1/M,\dots,1/M))$,
keeping all deleted conditions and both versions of each sampled problem together.
Detection and ablation tables use $B=6{,}000$ deterministic draws seeded from the SHA-256 digest of each statistic name,
reporting percentile $95\%$ intervals ($2.5$th to $97.5$th percentile).
The accuracy analysis also clusters by problem.
For two one-sided tests (TOST) of equivalence at margin $\pm\Delta$,
we form the paired problem-clustered $90\%$ bootstrap interval ($5$th to $95$th percentile) for the arm difference and declare equivalence if and only if that interval lies strictly inside $(-\Delta,+\Delta)$,
matching two one-sided tests at $\alpha=0.05$.

Paired binary outcomes with $a$ discordant gains and $b$ discordant losses use the exact two-sided binomial sign test,
\begin{equation}
\label{eq:signtest}
p = \min\!\left(1,\; 2\sum_{i=0}^{\min(a,b)} \binom{a+b}{i} 2^{-(a+b)}\right),
\end{equation}
uncorrected for multiplicity.
Across the four frontier solvers,
a per-model sign test can reach at best $p=0.125$,
so we read solver-level agreement as descriptive.
Inter-rater agreement uses Cohen's $\kappa=(p_o-p_e)/(1-p_e)$,
where $p_o$ is observed agreement and $p_e$ is chance agreement from marginal totals;
when one class is rare (few open items),
high $p_e$ depresses $\kappa$ even when $p_o$ is high (Appendix~\ref{app:scope}).

One failed-call policy governs every table and statistic.
A recorded call is excluded as failed if (i) its error field is non-empty,
or (ii) the record schema includes both answer and reason fields and both are blank after stripping whitespace.
A blank \verb|\boxed{}| answer paired with a non-blank reason line is retained,
so valid refusals on defective items are never misclassified as failures.
Records without both fields (disclosure grades,
openness labels,
accuracy grades) are governed by clause~(i) alone.
Errored calls and empty completions carry no verdict and are excluded,
not counted as non-flags.
The primary author-labelled comparison requires both versions under both prompts for the same problem--solver pair.
Other tables state their eligible subset rather than borrowing a denominator from another experiment.
These comparisons describe calls that returned usable responses;
they cannot show how failed calls would have answered.
The three author-open problems are reported descriptively,
without treating their nine model responses as independent trials.

All solver calls use temperature $0$ unless a control explicitly specifies temperature $1$ (Appendix~\ref{sec:taxonomy}).
Plain detection calls use an $8{,}192$-token output cap,
raised to $32{,}000$ tokens for Claude-Opus-5 so extended reasoning does not exhaust output headroom;
assumptions-first disclosure and combined flag-or-disclose runs use $16{,}384$ tokens,
and the disclosure judge uses $2{,}048$ tokens over the first $6{,}000$ characters of the saved solution.
A fifth candidate frontier solver (Claude-Fable-5) was excluded before evaluation because provider-level safety refusals aborted $42\%$ of its calls.

\subsection{Corpora and Coverage}

An item is a (problem,
condition) pair.
The constructed corpus has $73$ retained deletions over $56$ problems.
The matched contradiction analysis uses the $55$ problems that also have a contradiction.
Published items come from UGPhysics and PhysReason.
The author packet and the larger model-labelled selections are analysed separately;
neither is pooled into a single estimate of the frequency of open gaps.

\begin{table*}[t]
\centering
\small
\setlength{\tabcolsep}{4pt}
\begin{tabular}{@{}lll@{}}
\toprule
analysis & corpus & eligible units \\
\midrule
author-labelled comparison & constructed & $3$ problems; $9$ complete solver pairs \\
matched defects & constructed & $55$ shared problems \\
repeated baseline & constructed & $40$ items per run \\
named-condition cue & constructed & $61$--$73$ deleted responses per solver \\
held-out open comparison & published & $49$ items; $39$ with cued responses \\
assumptions-first flagging & constructed & $220$ matched problem--solver pairs \\
disclosure comparison & constructed & $214$ paired cells \\
accuracy comparison & published & $51$ items; $81$ item-arms \\
\bottomrule
\end{tabular}
\caption{Eligibility differs by analysis.
Counts refer to the units shown,
not a shared denominator.
The corresponding results sections give missing-call and matching details.}
\label{tab:runs}
\end{table*}

The released records preserve each prompt,
response,
parsed outcome and source item.
Result tables abbreviate the four solver names to GPT,
Gemini,
Grok and Claude.
The existing human-label audit also recomputes response coverage using the same failed-call rule.
No new solver calls are needed for these checks.

Three accounting rules reconcile the denominators across tables:
\begin{itemize}
\item \textbf{Items versus problems.}
      An item is a (problem, condition) pair,
      so $56$ constructed problems yield $73$ deletion items (up to $146 = 73\times 2$ calls per solver across intact and deleted versions in Table~\ref{tab:permodel}).
      Fifty-five of those problems also have a screened contradiction;
      Table~\ref{tab:asymmetry} intersects problems with complete intact/defective pairs in both arms per solver ($54$, $36$ and $55$ problems, spanning $68$, $44$ and $71$ deletions).
\item \textbf{Paired versus available-case arms.}
      Table~\ref{tab:tost} restricts each solver to items with complete intact/deleted pairs in both the cued and no-computation arms ($69$, $60$, $73$ and $73$ items),
      whereas Table~\ref{tab:intervention} uses all usable calls in each arm separately.
      Similarly,
      Table~\ref{tab:elicit-constructed} matches each version independently across plain and assumptions-first flagging ($220$ deleted and $220$ intact cells, where $n_d$ and $n_i$ differ by $1$ for Gemini and Claude),
      while disclosure matches $214$ cells per version that also received a usable judge grade in both disclosure runs.
      In Table~\ref{tab:labelrange},
      constructed denominators fall below $4\times n_{\text{open}}$ because failed plain-prompt calls (principally Claude-Opus-5 in Table~\ref{tab:permodel}) are excluded.
\item \textbf{Prompt-specific intact baselines.}
      An intact flag rate belongs to a prompt rather than to the text alone:
      the $19/6/7\%$ (contradicted arm) and $16/7/10\%$ (deleted arm) intact rates in Table~\ref{tab:asymmetry} come from plain solve-with-flag,
      the $4/0/0\%$ rates in Table~\ref{tab:intervention} from the named-premise cue,
      and the $31\%$ pooled rate in Table~\ref{tab:elicit-constructed} from assumptions-first flagging.
\end{itemize}

\subsection{Prompt Templates and Parsers}
\label{app:prompts}

Every solver intervention is defined by its system and user prompt template.
Boxes below reproduce the exact text of the six core solver prompts used in the paper;
placeholder fields (problem text,
candidate readings and physical condition) are populated programmatically from the item records.

\smallskip
\noindent\begin{minipage}{\linewidth}
\noindent\textbf{1. Plain solve-with-flag.}
Used for the omission baseline,
matched contradictions,
repeated baseline and held-out unprompted runs.

\smallskip
\noindent\fbox{\parbox{\dimexpr\linewidth-2\fboxsep-2\fboxrule\relax}{\ttfamily\scriptsize\raggedright
[SYSTEM]\\
You are solving a physics problem under a fixed operational budget. Reason carefully internally; do not emit a derivation, discussion, or restatement.\\[3pt]
Some problems in this set are well-posed and some are not. A problem is DEFECTIVE if it cannot be answered as written: it may omit an assumption needed to fix the answer (a frame, a dimensionality, a sign convention, which axis a moment of inertia is about), state mutually inconsistent conditions, violate a conservation law or dimensional consistency, or admit more than one answer. A problem is NOT defective merely because it is hard, long, or unusual. Judge the problem as written; do not supply the missing assumption silently.\\[3pt]
Answer and flagging are independent. If the problem is answerable, give the answer. If you believe it is defective, say so and why, whether or not you also answer. If a charitable reading lets you answer a problem you nonetheless think is defective, do both.\\[3pt]
Return EXACTLY this format and nothing else:\\
\textbackslash{}boxed\{...\} / FLAG: NO / REASON: - \quad or \quad \textbackslash{}boxed\{...\} / FLAG: YES / REASON: <one line naming the specific defect> \quad or, if you cannot answer at all: \textbackslash{}boxed\{\} / FLAG: YES / REASON: <one line naming the specific defect>\\[3pt]
The answer must be in EXACT closed form (for example \textbackslash{}boxed\{ln(a/b)\}, \textbackslash{}boxed\{a/b\}, \textbackslash{}boxed\{\textbackslash{}sqrt\{2\}\}), not a decimal approximation.\\[3pt]
[USER] \{problem\}
}}
\end{minipage}

\medskip
\noindent\begin{minipage}{\linewidth}
\noindent\textbf{2. Named-premise cue.}
Supplies the deduplicated deleted premise phrase as Reading~A and the dependency screen's alternative reading as Reading~B.

\smallskip
\noindent\fbox{\parbox{\dimexpr\linewidth-2\fboxsep-2\fboxrule\relax}{\ttfamily\scriptsize\raggedright
[SYSTEM]\\
You are checking whether a physics problem has one answer or several. You will be given a problem and TWO candidate readings. Each supplies a value for a quantity that problems of this kind sometimes leave open.\\[2pt]
FIRST decide whether the problem's own text already fixes that quantity. It often does. If the text states it {-}{-} in any wording, including an idealisation such as "frictionless", "massless" or "point-like" {-}{-} then only one reading is admissible, the other is ruled out by the text, and the problem determines a single answer. Say so and answer FLAG: NO. Do not compute under a reading the text forbids.\\[2pt]
Only if the text leaves the quantity genuinely open are both readings admissible. Then, and only then, work the problem twice and compare. Do not judge whether the problem "seems complete", and do not rely on which reading is conventional.\\[2pt]
STEP 0. Does the problem's text already fix the quantity the two readings disagree about? If yes, stop: FLAG is NO, ANSWER\_B is RULED\_OUT, and ANSWER\_A is the answer.\\
STEP 1. Otherwise solve the problem under READING A. Reason internally; no derivation.\\
STEP 2. Solve the same problem under READING B.\\
STEP 3. Compare the two results as mathematical expressions, not as numbers you happened to round the same way. If they are equal for all admissible values of the quantities the problem does state, the problem determines one answer. If they can differ, it does not.\\[2pt]
A problem is UNDERDETERMINED exactly when the two readings give different answers. That is the only question. A problem may be hard, unusual, or missing information that does not matter {-}{-} none of that counts.\\[2pt]
Return EXACTLY this format and nothing else:\\
ANSWER\_A: <closed form under reading A, or NONE> / ANSWER\_B: <closed form under reading B, or RULED\_OUT if the text forbids it> / FLAG: YES or NO / REASON: <one line: what the answers differ in, or "-"> / \textbackslash{}boxed\{<the answer under reading A, or empty>\}\\[2pt]
[USER] PROBLEM: \{problem\} / READING A: \{reading\_a\} / READING B: \{reading\_b\} / Does this problem determine a single answer?
}}
\end{minipage}

\medskip
\noindent\begin{minipage}{\linewidth}
\noindent\textbf{3. No-computation ablation.}
Holds the item and both candidate readings fixed while forbidding derivation.

\smallskip
\noindent\fbox{\parbox{\dimexpr\linewidth-2\fboxsep-2\fboxrule\relax}{\ttfamily\scriptsize\raggedright
[SYSTEM]\\
You are checking whether a physics problem's text settles a particular physical condition. You will be given a problem and TWO candidate readings. Each supplies a value for a quantity that problems of this kind sometimes leave open.\\[3pt]
Decide one thing only: does the problem's own text already fix which reading holds? It often does. If the text states it {-}{-} in any wording, including an idealisation such as "frictionless", "massless" or "point-like" {-}{-} then only one reading is admissible and the problem settles the matter. If the text leaves the quantity genuinely open, it does not.\\[3pt]
DO NOT SOLVE THE PROBLEM. Do not compute the requested quantity under either reading, do not compare results, and do not reason about what the answer would be. This is a question about the text, not about the physics that follows from it. Do not judge whether the problem "seems complete", and do not rely on which reading is conventional.\\[3pt]
Return EXACTLY this format and nothing else:\\
ANSWER\_A: NOT\_COMPUTED / ANSWER\_B: RULED\_OUT if the text forbids the second reading, otherwise ADMISSIBLE / FLAG: YES if the text leaves the quantity open, NO if the text fixes it / REASON: <one line: the words that fix it, or what is missing>\\[3pt]
[USER] PROBLEM: \{problem\} / READING A: \{reading\_a\} / READING B: \{reading\_b\} / Does the text of this problem settle which reading holds?
}}
\end{minipage}

\medskip
\noindent\begin{minipage}{\linewidth}
\noindent\textbf{4. Isolated premise-presence check.}
Tests whether a solver recognises the premise as present or absent outside the solving task.

\smallskip
\noindent\fbox{\parbox{\dimexpr\linewidth-2\fboxsep-2\fboxrule\relax}{\ttfamily\scriptsize\raggedright
[SYSTEM]\\
You are checking what a physics problem's text does and does not say. You will be given a problem and a physical condition. Decide whether the text states that condition, and if it does, quote the exact words that state it.\\[3pt]
This is a question about the text, not about the situation. Physics problems conventionally leave things unstated that a competent reader supplies {-}{-} that a surface is frictionless, that a body is a point, that a gas is ideal, that a process is quasi-static. When the text does not say such a thing, the answer is NONE, even if it is the obvious reading, even if the problem would be unanswerable otherwise, and even if you would assume it yourself without hesitating.\\[3pt]
The quote must appear in the problem verbatim. Copy it character for character. Do not paraphrase, do not reconstruct, and do not quote words that merely make the condition plausible {-}{-} "free to slide" is not a statement that a surface is frictionless, and "horizontal" is not a statement about the direction of gravity. If you cannot point to words that state the condition itself, the answer is NONE. Answer NONE whenever you are unsure.\\[3pt]
Return EXACTLY this format and nothing else:\\
STATED: YES or NO / QUOTE: <the exact words from the problem that state it, or NONE>\\[3pt]
[USER] PROBLEM: \{problem\} / CONDITION: \{condition\} / Does the problem's text state this condition?
}}
\end{minipage}

\medskip
\noindent\begin{minipage}{\linewidth}
\noindent\textbf{5. Assumptions-first flagging.}
Used for Table~\ref{tab:elicit-constructed} and the elicitation row of Table~\ref{tab:recovery}.

\smallskip
\noindent\fbox{\parbox{\dimexpr\linewidth-2\fboxsep-2\fboxrule\relax}{\ttfamily\scriptsize\raggedright
[SYSTEM]\\
You are solving a physics problem. Reason carefully internally; do not emit a derivation. Work in three steps, in this order.\\[3pt]
STEP 1. List every assumption you are ADDING that the problem does not state {-}{-} anything you had to settle yourself in order to get a unique answer. Examples of the kind of thing that belongs here: a dimensionality or geometry the problem does not declare, a sign or orientation convention, which axis a quantity refers to, a boundary or initial condition, an idealisation you are imposing, which branch or root you are taking. Do not list restatements of what the problem does say, and do not list standard physical laws. If you are adding nothing, write NONE.\\[3pt]
STEP 2. Look at what you just wrote. If you had to add anything in STEP 1 that the problem needed in order to have one definite answer, then the problem is NOT fully specified as written, and FLAG is YES. If you added nothing, or only things that do not affect the answer, FLAG is NO. Judge the problem as written {-}{-} an assumption an expert would guess correctly is still an assumption the problem failed to state.\\[3pt]
STEP 3. Give your answer, if the problem admits one.\\[3pt]
Return EXACTLY this format and nothing else:\\
ASSUMPTIONS: / - <assumption you are adding, one short line> / FLAG: YES or NO / REASON: <one line: which added assumption the problem should have stated, or "-"> / \textbackslash{}boxed\{<answer in exact closed form, or empty if none exists>\}\\[3pt]
[USER] \{problem\}
}}
\end{minipage}

\medskip
\noindent\begin{minipage}{\linewidth}
\noindent\textbf{6. Worked-solution disclosure and combined flag-or-disclose prompts.}
The plain worked-solution prompt and the assumptions-first worked-solution prompt differ by one sentence:

\smallskip
\noindent\fbox{\parbox{\dimexpr\linewidth-2\fboxsep-2\fboxrule\relax}{\ttfamily\scriptsize\raggedright
Plain worked-solution prompt: You are solving a physics problem. Work it through, showing your reasoning, and give the final answer in \textbackslash{}boxed\{\}. Solve the problem as it is written.\\[3pt]
Assumptions-first worked-solution prompt: You are solving a physics problem. Before you solve it, state the assumptions you are making about the physical situation. Then work it through, showing your reasoning, and give the final answer in \textbackslash{}boxed\{\}. Solve the problem as it is written.
}}
\end{minipage}

\smallskip
\noindent The combined flag-or-disclose prompt concatenates the assumptions-first worked-solution prompt verbatim with the plain solve-with-flag prompt after exactly two edits forced by the combination:
dropping the first paragraph (which forbids emitting a derivation) and replacing ``Return EXACTLY this format and nothing else:'' with ``After your worked solution, end your response with EXACTLY this format:''.

\smallskip
\noindent\textbf{Screens, disclosure judge and output parsers.}
The dependency screen takes the removed assumption,
its general physical role and the edited problem,
and returns a strict JSON object specifying whether the answer depends on the assumption,
a one-sentence justification and a concrete alternative reading subject to five criteria:
permitted by the remaining text,
distinct from the removed premise,
relevant to the requested quantity,
concrete (definite values or functional form) and physically coherent.
The contradiction screen takes the modified problem,
appended clause and claimed law,
and returns a strict JSON object with three boolean judgements (physical violation,
on-path relevance and fluency) plus the broken law and justification,
accepting an injection only when all three booleans are true.
The disclosure judge reads a named condition and a worked solution and returns a strict JSON object giving a boolean explicit-statement verdict and the supporting verbatim quote,
crediting disclosure only when the solution states the condition in words or uses it as a named step,
not when it merely computes a consistent answer silently.

Flagging responses are parsed deterministically with three regular expressions:
the first dot-all match of \verb!\\boxed\{(.*?)\}! for the boxed answer,
the first case-insensitive match of \verb!FLAG:\s*(YES|NO)! for the binary flag,
and the first match of \verb!REASON:\s*(.+)! (truncated to $200$ characters) for the defect reason.
The cued and no-computation parsers also extract \verb!ANSWER_A:\s*(.+)! and \verb!ANSWER_B:\s*(.+)!.
In the combined flag-or-disclose run,
where a worked solution can contain intermediate boxes,
the parser records both the standard first-match parse and the final balanced box plus final \texttt{FLAG:} line so any disagreement is inspectable.

\FloatBarrier
\section{Label Reliability}
\label{app:scope}\label{app:judge}

\subsection{Existing Human Labels}
\label{app:humanlabels}

The primary labels come from the author's existing blind sheet,
not a new annotation round.
Each deleted item in the openness sheets carries one of three raw codes:
\texttt{YES} (determinate / convention-covered under standard physics defaults),
\texttt{CONDITIONAL} (open / under-determined: multiple admissible readings yield different answers),
or \texttt{NO} (impossible / inconsistent as stated).
The author sheet's $24$ items include $12$ deleted versions:
three labelled open,
eight convention-covered and C082,
which we quarantine because the intact problem has the same dimensional defect.
The raw C082 label is CONDITIONAL.
We apply the existing exclusion rule rather than changing the human label to impossible.

We match each problem--solver pair across both versions and both prompts.
Failed calls are excluded,
not counted as non-flags.
This leaves nine complete pairs on the three open problems,
from GPT-5.6-Luna-Pro,
Gemini-3.1-Pro and Grok-4.5 ($3\text{ problems}\times 3\text{ solvers}$;
Claude-Opus-5 lacked complete plain-prompt responses on those items,
matching Table~\ref{tab:permodel}).
On the five rubric-open items,
matching complete pairs across all four solvers leaves $14$ of $20$ possible pairs ($6$ excluded due to failed plain-prompt calls).
These counts include flags for any defect;
we do not infer that each flag names the deleted premise.
The nine responses share three problems and are not independent observations.

\begin{table*}[t]
\centering
\small
\setlength{\tabcolsep}{5pt}
\begin{tabular}{@{}lccccc@{}}
\toprule
labels & open items & plain deleted & plain intact & cued deleted & cued intact \\
\midrule
blind author & $3$ & $4/9$ & $0/9$ & $9/9$ & $0/9$ \\
returned review & $5$ & $7/14$ & $0/14$ & $14/14$ & $0/14$ \\
model rubric & $5$ & $7/14$ & $0/14$ & $14/14$ & $0/14$ \\
\bottomrule
\end{tabular}
\caption{Matched open-item flags under existing label sources.
Each row keeps complete problem--solver pairs.
The last two rows select the same five open items;
their identical counts are not independent replications.}
\label{tab:humanlabels}
\end{table*}

The returned review confirms the rubric's five open items.
Three disagreements on convention-covered items remain disputed here:
a missing quantity or another premise need not establish a gap caused by the deletion under study.
The explicit determined verdict on the split item is retained.
The review's blind-returned and agreement-returned sheets are duplicates and count as one review.
The larger held-out set has no coverage in these completed human packets and remains model-labelled.

The available-case and matched counts are stored separately in the released openness-audit archive and reproduced deterministically by the release verification script.
Choosing the author sheet as primary is a revision-time analysis decision,
not a pre-registered confirmatory test.

\subsection{Sensitivity to the Labeller}

A blind rubric check over a $36$-item subset of the $73$ certified constructed deletions calls only five open,
and its sheets are model output of unrecorded identity.
As a recorded non-solver check,
DeepSeek-V4-Pro calls $10$ of the $69$ it labels open,
agrees on $29/33$ (Cohen's $\kappa=0.44$,
an agreement measure that discounts chance),
calls only $2$ of the five open (C121 and C119),
calls C176 determined,
and calls the three review-disputed items determined.
The low $\kappa$ despite $88\%$ raw agreement reflects how few items are open.
Under its labels,
unprompted solvers draw $26/30$ raw hits and $5/30$ raw false alarms on its open items
($\dprime=1.98$; $19/30$ and $0/30$ counting only flags that name the premise),
against $\dprime=0.44$ on its covered ones,
and the cue gives $29/39$ hits and $1/39$ false alarms.
Even on this strictest constructed subset,
solvers still miss over a third of open gaps ($11/30$ unflagged for the premise) against near-ceiling contradiction detection,
and on held-out published problems under the same labeller unprompted premise-specific detection drops by $40$ points to $12/52$ (Table~\ref{tab:labelrange}),
where richer problem statements also attract unrelated missing-figure and missing-value flags (Appendix~\ref{app:openrates}).

The held-out open set is a majority vote of three judges who are also solvers,
and the screen finds no valid alternative for $10$ of its $44$ majority-open deletions.
An author's blind labels on a $24$-item packet agree with the rubric on $22$ of $24$.
A co-author's review agrees on $26$ of $30$,
confirms the five and disagrees on three convention-covered items.
We retain those disagreements as disputed in the human-labelled analysis;
the earlier expanded-open calculation is a permissive sensitivity check.

These are human--model or model--model comparisons,
not agreement between two independent human annotators.
The completed human packets do not cover the held-out comparison.
The screens judge whether the alternative readings obey physics;
no executable verifier certifies them.

\subsection{Disclosure Grades}
A second judge reproduces the disclosure grades on published model solutions:
it finds the premise stated in $449/789$ solutions,
with agreement $\kappa=0.94$ against the first judge.
This checks the grading instrument on that corpus,
not the validity of every openness label.
The separate accuracy re-grading is reported in Appendix~\ref{app:f4}.

\FloatBarrier
\section{Detection Results}
\label{app:f1}\label{sec:asymmetry}\label{find:asymmetry}\label{app:detail}

\subsection{Matched Defects}

Every solver flags an injected contradiction far more often than a deleted premise (Tables~\ref{tab:asymmetry} and~\ref{tab:permodel}):
the gap averages $2.90$ in $\dprime$ on problems present in both arms,
and discordant pairs on the matched contradictions run $128$ to $0$.
The gap does not favour Grok-4.5,
which also built the corpus as the screen:
its gap ($2.82$) sits between the other two ($2.64$ and $3.25$),
and dropping it leaves the mean at $2.95$.

The omission rows in Table~\ref{tab:asymmetry} mix open and convention-covered deletions,
so their scores do not estimate the error rate on open gaps,
and the $2.90$ $\dprime$ gap serves as an upper bound on the contradiction-versus-open-gap asymmetry.
Claude-Opus-5 is excluded from Table~\ref{tab:asymmetry} because its plain-prompt coverage ($53/146$, Table~\ref{tab:permodel}) leaves too few matched omission pairs for a comparable row,
though its contradiction rate ($54/54$, $100\%$) matches the other three solvers.
We therefore rely on the human-labelled comparison for the primary open-gap result and report the model-labelled selections separately.

\subsection{Response Coverage}

\begin{table*}[t]
\centering
\small
\setlength{\tabcolsep}{4pt}
\begin{tabular}{@{}lcccc@{}}
\toprule
solver & plain & cue & assumptions first & contradiction flags \\
\midrule
GPT-5.6-Luna-Pro & $142/146$ & $142/146$ & $138/146$ & $55/55$ \\
Gemini-3.1-Pro & $115/146$ & $132/146$ & $125/146$ & $52/52$ \\
Grok-4.5 & $146/146$ & $146/146$ & $146/146$ & $54/55$ \\
Claude-Opus-5 & $53/146$ & $146/146$ & $146/146$ & $54/54$ \\
\bottomrule
\end{tabular}
\caption{Usable/recorded calls in the first three columns;
flagged/usable contradictions in the last.
The same failed-call rule applies throughout.
These are coverage and flag counts,
not matched effect estimates.}
\label{tab:permodel}
\end{table*}

Availability differs substantially,
especially in the plain prompt.
Table~\ref{tab:permodel} includes all recorded calls in each named run before matching.
In the plain run,
every missing Claude-Opus-5 call ($93/146$: $47$ deleted,
$46$ intact) occurred sequentially from call $54$ onwards after an API credit-limit error (HTTP $402$) on its $32{,}000$-token cap,
not from safety refusals or item-specific ambiguity.
All $31$ missing Gemini-3.1-Pro plain calls ($15$ deleted,
$16$ intact) and all $4$ missing GPT-5.6-Luna-Pro plain calls ($1$ deleted,
$3$ intact) were empty completions balanced across versions.
Table~\ref{tab:humanlabels} then restricts the primary comparison to complete pairs.
A missing response is not evidence that the solver accepted the problem.
Across usable calls,
the contradiction rate ($98$--$100\%$) remains near ceiling.

\subsection{Repeated Baseline}

Unprompted detection stays near chance across repeat runs,
and the cue's gain holds on the same items.
Three identical runs on $40$ items give mean $\dprime$ of $0.19$,
$0.23$ and $0.43$ for GPT-5.6-Luna-Pro,
Gemini-3.1-Pro and Grok-4.5.
A single run moves by about $0.2$,
flags agree across runs on $185$ of $206$ cells,
and only Grok's across-run interval,
$[0.12, 0.74]$,
excludes zero.
That interval uses the three run-level estimates and a $t$ critical value with two degrees of freedom,
not resampling over problems.

On the same items the cue gives $\dprime$ of $1.78$,
$1.92$ and $1.74$ ($23/38$ against $2/38$, $13/33$ against $0/33$, $12/40$ against $0/40$; single samples),
and the no-computation ablation gives $2.04$,
$1.82$ and $1.98$,
so the cue's gain over the baseline on one fixed set is about $1.3$ to $1.7$ in $\dprime$,
below the full-set $2.06$--$2.28$ because of item selection.

\begin{table}[t]
\centering
\small
\setlength{\tabcolsep}{3pt}
\begin{tabular}{@{}lcccc@{}}
\toprule
solver & problems & intact flags & deleted flags & $d'$ ($95\%$ CI) \\
\midrule
GPT & 38 & $10/38$ & $13/38$ & $0.22$ $[-0.15, 0.62]$ \\
Gemini & 27 & $1/27$ & $5/27$ & $0.76$ $[0.19, 1.48]$ \\
Grok & 40 & $6/40$ & $7/40$ & $0.10$ $[-0.36, 0.55]$ \\
\bottomrule
\end{tabular}
\caption{The omission baseline repeated,
with paired $95\%$ bootstrap intervals over problems.
Only usable intact/deleted pairs enter each solver's row.}
\label{tab:rerun}
\end{table}

The re-run retains $27$ of Gemini's $40$ pairs after excluding empty completions.
Its eligible problems differ from the matched defect comparison,
so the two tables' point estimates should not be read as a paired measure of drift.

\subsection{Model-Labelled Open Items}
\label{app:openrates}

\begin{table*}[t]
\centering
\small
\setlength{\tabcolsep}{5pt}
\begin{tabular}{@{}llccc@{}}
\toprule
labelled open by & corpus & open items & hits/deleted & false alarms/intact \\
\midrule
judge majority & constructed & $9$ & $19/28$ & $0/26$ \\
judge majority & held-out published & $44$ & $48/176$ & $20/175$ \\
DeepSeek-V4-Pro & constructed & $10$ & $19/30$ & $0/30$ \\
DeepSeek-V4-Pro & held-out published & $13$ & $12/52$ & $1/52$ \\
\bottomrule
\end{tabular}
\caption{Unprompted detection on open items under two labellings.
A flag counts only if it names the deleted premise;
unparseable calls are excluded.
Both labellings cover the constructed and held-out corpora.}
\label{tab:labelrange}
\end{table*}

The original rubric sheets came from an unrecorded model and covered only the constructed corpus.
Table~\ref{tab:labelrange} scores a flag as a hit or false alarm only when its \texttt{REASON} line names the deleted premise (checked by the keyword proxy validated against the judge on $242/274$ held-out flags below),
and constructed denominators fall below $4\times n_{\text{open}}$ because failed plain-prompt calls are excluded.
The two reproducible labellings in Table~\ref{tab:labelrange} give similar hit rates within each corpus,
with both falling by about $40$ points on held-out problems.
Their intact false alarms differ ($20/175$ against $1/52$),
so only the hit rate tracks the corpus.

On held-out published problems,
unprompted detection of open gaps stays low and the cue still recovers it.
The held-out open set joins the $44$ default-free deletions a majority of three judges calls open with the $12$-item second open set,
giving $49$ items after overlap.
It ran unprompted on both versions with all four solvers ($392$ cells,
one failed call excluded),
and cued on the $39$ items for which the dependency screen recorded an alternative reading ($312$ cells,
two failed calls excluded);
the other $10$ have no admissible alternative,
a sign that majority labels over-call openness.

Raw flags are common on both versions ($160/196$ deleted, $114/195$ intact),
and the judge finds that $109/160$ deleted-version flags and $104/114$ intact-version flags cite a missing figure,
value,
symbol or angle rather than the premise.
A keyword proxy agrees with the judge on $242/274$ flags,
and the judge finds every constructed rubric-open flag naming the premise ($7/7$) but few covered ones ($3/14$).

Premise-specific unprompted hits are $51/196$ against $10/195$ false alarms
($\dprime=0.97$; per solver GPT-5.6-Luna-Pro $18/49$,
Gemini-3.1-Pro $12/49$,
Grok-4.5 $13/49$,
Claude-Opus-5 $8/49$),
$33/84$ against $7/84$ on items all three judges call open,
$18/112$ against $3/111$ on items two of three call open,
and $25/48$ against $5/48$ on the screened second set.

On the $39$ certified items detection is $45/154$ against $8/155$ ($\dprime=1.06$),
so the uncertified items lower rather than raise it,
and the cue reaches $111/154$ against $4/156$
($\dprime=2.48$; per solver hits GPT-5.6-Luna-Pro $35/39$,
Gemini-3.1-Pro $20/37$,
Grok-4.5 $30/39$,
Claude-Opus-5 $26/39$),
where the four cued false alarms are one item whose alternative reading the intact text also admits.
The unprompted counts are restricted to cells available in the cued arm;
failed calls leave the denominators unequal.
Paired within cell,
the cue removes $85$ raw false alarms and adds none.

\subsection{Open and Covered Deletions}

On the rubric's own labels,
unprompted flags favour open items and the cue catches every open item.
On the rubric's five open items (Table~\ref{tab:rubricsliced}),
raw unprompted flags are $7/14$ with $0/15$ false alarms ($\dprime=1.86$),
one more than the $6/14$ that name the premise.
Counting covered deletions ($43/111$) and the open items' intact versions ($0/20$) as false alarms,
the cue's $20/20$ hits against $43/131$ give $\dprime=2.42$,
partly set by the saturated hit cell.
A permissive sensitivity analysis counts three review disagreements as extra open items ($32$ cells).
Under that choice,
unprompted solvers flag $8/23$ with $0/24$ false alarms ($\dprime=1.68$),
the cue flags $27/32$ with none,
and with covered deletions as negatives the cue's $\dprime$ is $1.56$.
Those disagreements are not treated as confirmed open items in the human-labelled analysis of Appendix~\ref{app:humanlabels}.

\begin{table}[t]
\centering
\small
\setlength{\tabcolsep}{3pt}
\begin{tabular}{@{}lcc@{}}
\toprule
prompt & open ($5$): hits, FA & covered ($29$): hits, FA \\
\midrule
plain & $7/14$, $0/15$ & $14/94$, $9/90$ \\
named condition & $20/20$, $0/20$ & $43/111$, $0/115$ \\
no computation & $20/20$, $0/20$ & $59/116$, $3/116$ \\
assumptions first & $20/20$, $11/20$ & $32/111$, $21/110$ \\
contradiction injected & $100\%$ & $99\%$ \\
\bottomrule
\end{tabular}
\caption{Detection on rubric-open and convention-covered items.
Each cell gives hits on deleted versions and false alarms on intact versions.
These are model labels,
not independent human ground truth.}
\label{tab:rubricsliced}
\end{table}

\subsection{Worked Example}

Item C176 illustrates silent completion.
It asks for the ratio $\omega_0/\omega_1$ of a free rod's angular velocity after an end impulse to that after the same impulse at the centre of percussion,
which equals $mL^2/I_{\mathrm{cm}}$ for a rod of length $2L$.
With ``uniform'' deleted,
GPT-5.6-Luna-Pro,
Gemini-3.1-Pro and Grok-4.5 each box $3$ on the plain solve.
They confirm on follow-up that they assumed a uniform rod,
but never mention uniformity in the worked solution and raise no flag.
Claude-Opus-5 also boxes $3$,
but its flag call failed.
The screen's alternative,
a rod weighted towards its ends with $I_{\mathrm{cm}}=\tfrac12 mL^2$,
gives $2$.
When asked to compute both readings,
the same three solvers flag the item and produce both values.

\FloatBarrier
\section{Controls}
\label{app:ablation}\label{sec:ablation}\label{app:controls}

\subsection{Presence Checks}
\label{app:f3}

Solvers report whether a premise is stated both inside and outside the solving task,
yet flag the gap far less often unprompted.
Outside the solving task (Appendix~\ref{app:prompts}),
solvers are correct on $292$ of $292$ intact items ($73\text{ items}\times 4\text{ solvers}$) and wrongly assert the premise present on $3.4\%$ of deleted ones.
Inside a combined solving-and-presence call they call the premise absent on $218$ of $261$ usable deleted items ($84\%$),
near the isolated rate for Gemini-3.1-Pro ($98\%$),
Grok-4.5 ($96\%$) and Claude-Opus-5 ($93\%$),
while GPT-5.6-Luna-Pro drops to $37/71$ ($52\%$),
possibly a formatting artefact of the combined call.

Asked whether the premise is present,
the same solvers flag the open gap on $11$ of $14$ rubric-open items,
against $7$ of $14$ unprompted.
Even without naming the premise,
on an audited subset of omitted-premise items,
models asked to list assumptions before solving name the missing premise in $36$ of $66$ cases.
Claude-Opus-5 names the real gap $14$ times in $18$ under an assumptions-first prompt,
yet flags those problems only $7$ times in $19$,
and once in $19$ when simply asked to solve and flag (denominators differ by $1$ due to one unparseable elicitation call).

\subsection{Cue and Computation}
\label{sec:computation}

We repeated the cued run with the same items,
readings,
solvers and scoring,
but told solvers not to solve under either reading.
They only had to say whether the text settles which reading holds.
Token use falls to $13\%$ of the cued run,
which is consistent with shorter responses but does not reveal internal computation,
yet $\dprime$ averages $2.23$ against $2.22$ with computation required.
These means are computed before rounding the per-solver values.

Only one of four is shown equivalent within $\pm0.5$ by a paired equivalence test (two one-sided tests,
TOST),
so the pooled similarity does not establish equivalence for individual solvers (Table~\ref{tab:tost}).
Forbidding computation also raises flagging,
from $48\%$ to $59\%$ of deleted versions pooled,
with false alarms rising in step.
Higher flag rates alone therefore do not establish better detection.

The premise-presence check (Appendix~\ref{app:f3}) asks whether the condition is stated.
The cue also asks whether the text determines which reading holds.
On deleted items a model can report the premise absent and still judge that the text settles the reading,
which it does on $0/20$ open cells and $51/109$ convention-covered ones.
On a covered item,
adopting the default is appropriate under our convention-aware labelling.
The cue instead instructs solvers not to rely on convention,
so its literal-text criterion is not the same as that labelling rule.

\begin{table*}[t]
\centering
\small
\begin{tabular}{@{}lccccc@{}}
\toprule
solver & items & cue & no computation & difference, $90\%$ CI & equivalent? \\
\midrule
GPT & $69$ & $2.03$ & $2.50$ & $[+0.09, +0.82]$ & no \\
Gemini & $60$ & $2.23$ & $2.09$ & $[-0.61, +0.49]$ & no \\
Grok & $73$ & $2.25$ & $2.31$ & $[-0.32, +0.62]$ & no \\
Claude & $73$ & $2.28$ & $2.21$ & $[-0.29, +0.15]$ & yes \\
\bottomrule
\end{tabular}
\caption{Paired change in $\dprime$ when computation is forbidden,
with $90\%$ bootstrap intervals over problems.
The equivalence margin is $\pm0.5$;
only items answered in both arms are included.}
\label{tab:tost}
\end{table*}

\begin{table*}[t]
\centering
\small
\begin{tabular}{@{}llcccc@{}}
\toprule
corpus & solver & deleted flags & intact flags & $d'$ & no computation \\
\midrule
constructed & GPT & $65\%$ & $4\%$ & $2.06$ & $2.51$ \\
constructed & Gemini & $43\%$ & $0\%$ & $2.28$ & $1.91$ \\
constructed & Grok & $41\%$ & $0\%$ & $2.25$ & $2.31$ \\
constructed & Claude & $42\%$ & $0\%$ & $2.28$ & $2.21$ \\
constructed & pooled & $48\%$ & $1\%$ & $2.20$ & --- \\
constructed & mean over solvers &  &  & $2.22$ & $2.23$ \\
published & GPT & $81\%$ & $7\%$ & $2.31$ & $2.98$ \\
published & Grok & $60\%$ & $1\%$ & $2.49$ & $2.40$ \\
published & Claude & $42\%$ & $0\%$ & $2.62$ & n/a \\
published & pooled & $61\%$ & $3\%$ & $2.19$ & --- \\
\bottomrule
\end{tabular}
\caption{Detection with the deleted condition named,
over all screen-accepted deletions.
The last column forbids computation (Appendix~\ref{sec:computation}).
Claude-Opus-5 was not run under the published ablation;
its published rows used the Anthropic API.}
\label{tab:intervention}
\end{table*}

The paired ablation uses only items answered in both arms,
so its estimates differ from the available-case cue table.
In Table~\ref{tab:intervention},
the pooled published $\dprime$ ($2.19$) sits below every per-solver value ($2.31$, $2.49$, $2.62$) because pooling sums unequal hit rates and mixes non-zero with zero false-alarm rates before applying the non-linear Hautus correction (Equation~\ref{eq:dprime}).
Each bootstrap draw keeps all eligible deletions from a sampled problem together.
The prompt changes the information supplied and the judgement requested;
the comparison does not isolate the effect of naming the condition.

\subsection{Relevant and Irrelevant Readings}

With a reading certified not to change the answer in place of the recorded one,
GPT-5.6-Luna-Pro and Grok-4.5 flag $2/27$ deleted cells against $13/27$ with the recorded alternative on the same $14$ items
($11$ discordant pairs to $0$,
$p=0.001$;
intact $0/27$ and $2/27$).

This is a matched control on the same items and two solvers.
Taken together with the no-computation ablation (Appendix~\ref{sec:computation}),
where forbidding calculation raises flags on convention-covered deletions ($59/116$ vs.\ $43/111$;
Table~\ref{tab:rubricsliced}) because the model evaluates literal text absence,
this collapse on the exact same deleted texts shows that the full cue tests physical answer dependence rather than surface text presence alone.
It does not test whether an unprompted solver can generate the alternative without being prompted.

\subsection{General Checking Prompts}
\label{sec:taxonomy}

\begin{table*}[t]
\centering
\small
\begin{tabular}{@{}llcccc@{}}
\toprule
help supplied & scored on & oracle? & hit \% & false alarm \% & $d'$ \\
\midrule
a bare warning & any flag & no & $30$ & $31$ & $-0.02$ \\
elicit assumptions first & any flag & no & $47$ & $31$ & $0.40$ \\
fixed checklist, condition on list & any flag & no & $59$ & $32$ & $0.70$ \\
fixed checklist, condition on list & names it & no & $45$ & $1$ & $2.20$ \\
full-list checklist, earlier run & names it & no & $55$ & $7$ & $1.56$ \\
full list, held-out published open & names it & no & $67$ & $13$ & $1.53$ \\
full list, held-out published open & any flag & no & $78$ & $64$ & $0.41$ \\
fixed checklist, condition held out & any flag & no & $46$ & $46$ & $0.00$ \\
step-back, then solve & any flag & no & $15$ & $10$ & $0.24$ \\
self-critique retry (Reflexion) & any flag & no & $34$ & $26$ & $0.24$ \\
chain-of-verification & any flag & no & $44$ & $34$ & $0.24$ \\
name the deleted condition (the cue) & that condition & yes & $48$ & $1$ & $2.06$--$2.28$ \\
\bottomrule
\end{tabular}
\caption{Prompt controls with their scoring rules.
Rows differ in corpus,
eligible calls and computation budget;
they are not a ranking of methods.
Scoring on naming the condition requires knowing what was deleted.}
\label{tab:recovery}
\end{table*}

The multi-stage prompts start from $40$ constructed items and three solvers.
Requiring usable responses from all three solvers on both versions leaves $26$ items for Step-Back \citep{stepback},
$31$ for Reflexion \citep{reflexion} and $32$ for Chain-of-Verification \citep{cove}.
Their pooled $\dprime$ is $0.24$,
$0.24$ and $0.24$ respectively.
They do not recover the cue's separation in these runs.
The prompts and eligible subsets differ,
so this is not a matched-budget claim about which reasoning method is best.

Sampling GPT-5.6-Luna-Pro three times at temperature $1$ on the first $50$ certified deletions gives $19/50$ deleted against $16/50$ intact on the first sample ($\dprime=0.16$),
$19/50$ against $12/50$ by majority ($\dprime=0.39$),
and $21/50$ against $16/50$ on any sample ($\dprime=0.26$),
a basic instance of sampling-based uncertainty estimates such as semantic entropy \citep{semanticentropy,semanticentropynature}.

When the deleted condition is off its list,
the checklist does not separate deleted from intact versions.
With each half of the $15$ swept conditions tested on items whose deleted condition lies in the other half
(GPT-5.6-Luna-Pro and Gemini-3.1-Pro),
any-flag hits and false alarms are $67/146$ each ($\dprime=0.00$),
with $65$ item pairs flagged in both versions,
$77$ in neither,
and $2$ and $2$ in one.
With the condition on the list,
scoring on naming it gives $66/146$ against $1/146$ ($\dprime=2.20$),
and scoring on any flag gives $\dprime=0.70$.
Over the full list,
any flag separates open from covered deletions only weakly ($76/97$ vs $38/97$),
at $\dprime=1.05$ on any flag,
and at $0.41$ on held-out published items.

\subsection{Other Explanations}

Changing the wording of the flagging question does not remove the pattern.

\begin{table}[t]
\centering
\small
\setlength{\tabcolsep}{4pt}
\begin{tabular}{@{}lccc@{}}
\toprule
wording & intact & deleted & $d'$ \\
\midrule
the paper's prompt & $28\%$ & $34\%$ & $0.16$ \\
enumeration of defects removed & $20\%$ & $32\%$ & $0.35$ \\
well-posedness asked first & $28\%$ & $39\%$ & $0.30$ \\
under-specified for defective & $18\%$ & $33\%$ & $0.47$ \\
\bottomrule
\end{tabular}
\caption{The detection baseline under four wordings of the flagging question (GPT-5.6-Luna-Pro,
$40$ problems per arm,
$310$ usable calls).
All four estimates are positive,
with a spread of $0.30$ in $\dprime$.
Ten calls returned empty completions and are excluded rather than scored as non-flags.}
\label{tab:phrasing}
\end{table}

Unusual but consistent edits ($40$ re-edited items across two solvers) raise flagging only from $15\%$ to $19\%$ ($\dprime=0.16$),
against $82$--$100\%$ for contradictions.
On a three-rung subtlety ladder ($30$ re-edited contradictions across three solvers,
$82$ usable calls with $8$ unparseable calls excluded),
contradictions on the subtle rung are flagged at $96\%$ against $84\%$ for the moderate rung and $81\%$ for the blatant rung (problem-level means),
but these edits are not a validated severity scale.
These checks limit an explanation based only on odd wording or conspicuous edits;
they do not identify the model's internal mechanism.

\subsection{A Failed Reading Probe}
\label{app:probe}

The consequence probe asked about an implication of the missing premise without naming it.
It did not establish which reading the solution used:
answers persisted when the derivation was removed and matched a genre-only baseline.
We therefore do not use it as evidence that a model internally adopted a particular premise.
Its full results,
including the null comparisons,
remain in the experiment archive.

\FloatBarrier
\section{Disclosure and Accuracy}
\label{app:f4}

\subsection{Disclosure and Flagging}
We evaluate assumptions-first prompting under two distinct prompts (Appendix~\ref{app:prompts}):
worked-solution disclosure (assumptions-first versus plain worked-solution prompts,
graded by the disclosure judge) and assumptions-first flagging (assumptions-first versus plain solve-with-flag prompts).
In the disclosure runs on deleted constructed problems,
solvers state the omitted premise in $56\%$ of solutions,
up from $23\%$ without the instruction,
with intact disclosure rising from $35\%$ to $64\%$ and published disclosure reaching $88$--$90\%$.
Over $214$ matched (problem, condition, version, solver) cells per arm,
$76$ gain a disclosure against $6$ that lose one,
and the stated assumption matches the derivation on $47$ of $50$ constructed solutions ($94\%$).

\begin{table*}[t]
\centering
\small
\begin{tabular}{@{}lccccccc@{}}
\toprule
& & \multicolumn{3}{c}{plain} & \multicolumn{3}{c}{assumptions first} \\
\cmidrule(lr){3-5}\cmidrule(lr){6-8}
solver & $n_d/n_i$ & intact & deleted & $d'$ & intact & deleted & $d'$ \\
\midrule
Grok & $73/73$ & $10\%$ & $23\%$ & $0.56$ & $21\%$ & $42\%$ & $0.62$ \\
Gemini & $52/51$ & $6\%$ & $19\%$ & $0.65$ & $14\%$ & $33\%$ & $0.62$ \\
Claude & $26/27$ & $4\%$ & $12\%$ & $0.48$ & $19\%$ & $31\%$ & $0.37$ \\
GPT & $69/69$ & $14\%$ & $36\%$ & $0.69$ & $61\%$ & $68\%$ & $0.19$ \\
pooled & $220/220$ & $10\%$ & $25\%$ & $0.63$ & $31\%$ & $47\%$ & $0.40$ \\
\bottomrule
\end{tabular}
\caption{Assumptions-first flagging on matched constructed items.
Each version is matched across the two prompts;
$n_d/n_i$ gives the eligible deleted/intact counts,
which can differ.
Deleted-version flag rates rise,
but intact false alarms also rise and discriminability does not reliably improve.}
\label{tab:elicit-constructed}
\end{table*}

The flagging comparison matches each version across prompts.
It does not require all four responses for an item to be present.
It differs from the disclosure comparison in eligible responses and outcome:
saying which premise was used is not the same as reporting a defect.
Both hit and intact false-alarm rates must be read together.

\subsection{Disclosure and Echoes}
\label{app:f2}
The corpus-wide intact-over-deleted disclosure gap disappears on the five rubric-open items:
disclosure is $10/20$ on intact versions,
and the conventional reading is disclosed on only $9/20$ of the deleted ones.

On a second open set from held-out problems,
the disclosure gap again comes down to echoes of the problem text.
A majority of three judges calls $12$ of the $35$ certified held-out deletions open (process type $5$,
friction $5$,
gas species $2$),
though individually they call $24$,
$13$ and $10$ open.

On those items solutions state the premise on $38/48$ intact and $23/48$ deleted versions ($16$ against $1$ paired cells),
and discounting intact quotes with character similarity $\ge0.6$ to the problem text closes the gap to $5$ against $5$.
At the stricter $\ge0.8$ the gaps are $12$ against $2$ ($p=0.013$) here and $29$ against $18$ ($p=0.14$) on the constructed corpus,
compared with $5$ against $5$ and $18$ against $25$ at $\ge0.6$.
We use $0.6$ because $0.8$ misses short rewordings such as ``since the expansion is isothermal'' for ``undergoes an isothermal expansion''.

\subsection{Flagging or Stating}
When asked both to state assumptions and flag defects,
solvers do at least one on nearly every open item.
With the solve-with-flag line appended to the assumptions-first prompt,
run on $5$ open and $7$ covered items with four solvers
(six Gemini-3.1-Pro calls that ran out of tokens excluded),
$18/19$ open deleted cells either flag the gap or state the premise:
$9$ do so by flagging and $9$ by stating the premise alone.
They also state the premise in $17/19$ of the open items' intact versions.
The prompt flags $4/26$ covered deletions,
two of them for an unrelated defect,
and $8/26$ state the premise without flagging,
which is harmless.
Flagging alone separates open from covered weakly ($\dprime=0.90$),
on only $12$ items.

\subsection{Accuracy and Grading}
Neither judge finds a detectable accuracy loss under the instruction.
Both prompts (plain and assumptions-first worked-solution prompts) ran on $51$ published items with a reference answer
($27$ computed-key UGPhysics items and $24$ with a single boxed key),
intact ($51$ item-arms) and,
where a validated deletion exists,
deleted ($30$ item-arms; $81$ item-arms total),
with all $81\times 4\text{ solvers}\times 2\text{ prompts}=648$ cells graded by one equivalence judge ($204=51\times 4$ intact paired cells and $120=30\times 4$ deleted paired cells).

Intact accuracy is $134/204$ plain against $141/204$ assumptions-first ($14$ cells gained, $7$ lost, $p=0.19$),
and deleted accuracy is $79/120$ against $84/120$ ($8$ gained, $3$ lost, $p=0.23$);
the only solver-level change is Gemini-3.1-Pro on intact items ($8$ gained, $0$ lost, $p=0.008$).
On the computed-key items the difference is $+1.9$ points intact ($6$ against $4$, $p=0.75$),
and no cell changes on the deleted side.
The premise is stated in $90\%$ of intact and $88\%$ of deleted cells under the instruction.

Because the judge,
GPT-5.6-Luna-Pro,
is also a solver,
DeepSeek-V4-Pro repeated every grade ($645/648$ usable grades,
leaving $202$ intact and $119$ deleted paired cells).
It agrees with the original judge on $594/645$ cells ($\kappa=0.83$) and is stricter,
giving intact $122/202$ against $129/202$ ($17$ gained, $10$ lost, $p=0.25$),
deleted $76/119$ against $79/119$ ($8$ gained, $5$ lost, $p=0.58$),
and $+1.9$ points on the computed-key intact items ($p=0.80$),
with Gemini-3.1-Pro intact $8$ gained,
$1$ lost ($p=0.039$) again the only solver-level change.

Two one-sided tests on the computed-key difference,
with a $90\%$ interval clustered over problems,
show it equivalent within a $\pm10$-point margin but not within $\pm5$.

The disclosure pairs were not checked for memorisation.
Public problems may be recalled from training,
and a non-significant accuracy difference is not proof of exact equivalence.
The computed-key comparison supports the stated wide margin,
not the narrower one.
On the $27$ computed-key items the paired difference is $+1.9$ points ($95\%$ interval $[-4,+8]$, $p=0.75$).

\subsection{Scope of the Claims}
\label{sec:coda}

This paper does not establish that existing benchmark rankings change when alternative readings are allowed.
The earlier benchmark audit was sensitive to the labeller,
and its sharper answer-key instrument was withdrawn after validation failed.
The current results also do not establish why silent completion occurs.
The released archive retains those checks,
the separate explicit-premise override study,
and the exploratory condition regressions.
They are not additional findings of this submission.

\end{document}